\pdfoutput=1
\documentclass{article}

\usepackage{iclr2027_conference}
\usepackage{charter}
\usepackage[scaled=0.92]{helvet}
\usepackage{courier}
\usepackage{textcomp}
\makeatletter
\DeclareFontFamily{T1}{bch}{}
\DeclareFontFamily{TS1}{bch}{}
\DeclareFontShape{T1}{bch}{m}{n}{<-> s*[0.93] bchr8t}{}
\DeclareFontShape{T1}{bch}{m}{sc}{<-> s*[0.93] bchrc8t}{}
\DeclareFontShape{T1}{bch}{m}{sl}{<-> s*[0.93] bchro8t}{}
\DeclareFontShape{T1}{bch}{m}{it}{<-> s*[0.93] bchri8t}{}
\DeclareFontShape{T1}{bch}{b}{n}{<-> s*[0.93] bchb8t}{}
\DeclareFontShape{T1}{bch}{b}{sc}{<-> s*[0.93] bchbc8t}{}
\DeclareFontShape{T1}{bch}{b}{sl}{<-> s*[0.93] bchbo8t}{}
\DeclareFontShape{T1}{bch}{b}{it}{<-> s*[0.93] bchbi8t}{}
\DeclareFontShape{TS1}{bch}{m}{n}{<-> s*[0.93] bchr8c}{}
\DeclareFontShape{TS1}{bch}{m}{sl}{<-> s*[0.93] bchro8c}{}
\DeclareFontShape{TS1}{bch}{m}{it}{<-> s*[0.93] bchri8c}{}
\DeclareFontShape{TS1}{bch}{b}{n}{<-> s*[0.93] bchb8c}{}
\DeclareFontShape{TS1}{bch}{b}{sl}{<-> s*[0.93] bchbo8c}{}
\DeclareFontShape{TS1}{bch}{b}{it}{<-> s*[0.93] bchbi8c}{}
\DeclareFontShape{T1}{bch}{bx}{n}{<->ssub * bch/b/n}{}
\DeclareFontShape{T1}{bch}{bx}{sc}{<->ssub * bch/b/sc}{}
\DeclareFontShape{T1}{bch}{bx}{sl}{<->ssub * bch/b/sl}{}
\DeclareFontShape{T1}{bch}{bx}{it}{<->ssub * bch/b/it}{}
\DeclareFontShape{TS1}{bch}{bx}{n}{<->ssub * bch/b/n}{}
\DeclareFontShape{TS1}{bch}{bx}{sl}{<->ssub * bch/b/sl}{}
\DeclareFontShape{TS1}{bch}{bx}{it}{<->ssub * bch/b/it}{}
\makeatother

\usepackage[utf8]{inputenc}
\usepackage[T1]{fontenc}
\usepackage[hidelinks]{hyperref}
\usepackage{url}
\usepackage{booktabs}
\usepackage{amsfonts}
\usepackage{amssymb}
\usepackage{amsmath}
\usepackage{nicefrac}
\usepackage{microtype}
\usepackage{xcolor}
\usepackage{graphicx}
\usepackage{multirow}
\usepackage{caption}
\usepackage{subcaption}
\usepackage{enumitem}
\usepackage{float}
\usepackage{placeins}


\definecolor{ARred}{HTML}{B22222}
\definecolor{MAEblue}{HTML}{1E3A8A}
\definecolor{CLgreen}{HTML}{15803D}

\title{\vspace*{-30pt}\upshape\bfseries\fontsize{15.5}{19.5}\selectfont An Empirical Comparison of Pretraining Objectives \\ for EEG Foundation Models}

\newcommand{\aff}{}
\author{%
  \hspace*{-\tabcolsep}{\normalfont\bfseries\fontsize{9.5}{13}\selectfont Jiansheng Niu\aff, Maurice Abou Jaoude\aff,
  Aravind Ravi\aff, Taha Morshedzadeh\aff,} \\
  \hspace*{-\tabcolsep}{\normalfont\bfseries\fontsize{9.5}{13}\selectfont Nicolas Florez Torres\aff, David Marcel Baum\aff, Christopher Aimone\aff} \\[9pt]
  \hspace*{-\tabcolsep}{\normalfont\fontsize{8.5}{11}\selectfont InteraXon Inc.}
}
\iclrfinalcopy

\makeatletter
\renewenvironment{abstract}{\par\vskip -0.06in\noindent\bfseries\ignorespaces}{\par\vskip 1.5ex}
\def\section{\@startsection {section}{1}{\z@}{-2.0ex plus
    -0.5ex minus -.2ex}{1.5ex plus 0.3ex
minus0.2ex}{\large\bfseries\raggedright}}
\def\subsection{\@startsection{subsection}{2}{\z@}{-1.8ex plus
-0.5ex minus -.2ex}{0.8ex plus .2ex}{\normalsize\bfseries\raggedright}}
\def\subsubsection{\@startsection{subsubsection}{3}{\z@}{-1.5ex
plus      -0.5ex minus -.2ex}{0.5ex plus
.2ex}{\normalsize\bfseries\raggedright}}
\def\@seccntformat#1{\csname the#1\endcsname.\hspace{0.6em}}
\makeatother
\begin{document}

\maketitle
\lhead{}\renewcommand{\headrulewidth}{0pt}
\fancypagestyle{firstpage}{\fancyhf{}\renewcommand{\headrulewidth}{0pt}%
  \rhead{\fontsize{8.5}{10}\selectfont\itshape 2 December 2026}\cfoot{\thepage}}
\thispagestyle{firstpage}
\makeatletter
\renewcommand{\footnoterule}{\kern-3pt{\color[HTML]{85818C}\hrule width\textwidth height 0.5pt}\kern 2.5pt}
\begingroup\renewcommand{\thefootnote}{}\long\def\@makefntext#1{\noindent #1}%
\footnotetext{\fontsize{8}{10}\selectfont\itshape Correspondence to: chris@interaxon.ca}\endgroup
\makeatother

\begin{abstract}
Pretraining objectives are a central design choice for EEG foundation models, yet their effects are
difficult to isolate because existing models also differ in data, architecture, and evaluation. We compare
masked autoencoding (MAE), autoregressive prediction (AR), and subject-level contrastive learning (SLCL) using
a shared tokenizer and backbone pretrained on 50{,}894 hours of consumer EEG, and evaluate them on eight
downstream tasks.
The objective shapes both downstream strengths and their distribution across layers. MAE learns the most broadly
useful representations, with performance peaking at intermediate layers. AR and SLCL
specialize in temporal prediction and subject-specific information, respectively. However, specialization can
reduce downstream usefulness: SLCL falls below an untrained network on two tasks. To investigate these
differences, we remove linear associations with six classical EEG feature families at every layer. Each task
uses a different combination of classical EEG features, which form a shared foundation across objectives in
early layers. Pretraining adds task-relevant information beyond their linear contribution: these gains emerge
early for SLCL, in the middle layers for MAE, and later for AR. Together, these findings show how pretraining
formulations shape the development and retention of task capabilities, supporting the joint selection of
objective and layer for each downstream task.
\end{abstract}

\section{Introduction}
\label{sec:intro}

Electroencephalography (EEG) non-invasively records brain activity with high temporal resolution and relatively low cost, supporting applications in brain-computer interfaces (BCI), clinical assessment, and mental state decoding. Yet, EEG signals are inherently difficult to decode due to low signal-to-noise ratio, non-stationarity, and pronounced inter-subject variability. Foundation models address these challenges by learning representations from large unlabelled EEG corpora that transfer through fine-tuning or linear probing and can outperform supervised learning from scratch when labels are limited~\citep{banville2021ssl,jiang2024labram,ouahidi2025reve,doner2025luna,jiang2025neurolm,niu2025muse}.

Self-supervised pretraining learns from unlabelled data through objectives that shape the resulting representations. In natural language processing, autoregressive
(AR) next-token prediction has been the dominant
paradigm~\citep{radford2018gpt,brown2020}, while masked prediction remains
central to representation learning~\citep{devlin2019bert}. In computer vision,
the trajectory has been more varied: contrastive learning (CL) closed much of
the gap with supervised features~\citep{chen2020simclr}, masked autoencoders
(MAE) showed that reconstructing heavily masked images yields strong
representations~\citep{he2022mae}, and autoregressive image modelling has
re-emerged as a competitive alternative~\citep{elnouby2024aim,fini2025aimv2}. Together, prior work suggests distinct representational biases: masked reconstruction favours contextual integration, AR emphasizes predictive dependencies~\citep{zhang2024lookahead}, and CL promotes features shared across paired views or modalities~\citep{radford2021clip}. This motivates a controlled examination of how these objectives shape EEG representations and transfer across tasks.

These pretraining paradigms are increasingly being adapted to physiological time-series data. In photoplethysmography (PPG) and electrocardiography (ECG), \citet{abbaspourazad2024} showed that subject-level contrastive learning captures participant-specific physiological information, while \citet{narayanswamy2024lsm} demonstrated predictable scaling of masked-input modelling across wearable sensor data. In electromyography (EMG), aligning EMG with complementary pose information through contrastive learning improved gesture generalization~\citep{cui2025cpep}.

In EEG, foundation-model development has centred primarily on masked prediction. LaBraM~\citep{jiang2024labram} tokenizes EEG patches into discrete neural codes and predicts masked codes from visible context, providing an MAE formulation compatible with a shared tokenizer. Subsequent models extend masked pretraining to heterogeneous recording configurations through Fourier-based positional encodings in REVE~\citep{ouahidi2025reve}, topology-agnostic latent compression in LUNA~\citep{doner2025luna}, and a shared EEG--MEG sensor space in BrainOmni~\citep{xiao2025brainomni}. These models demonstrate the flexibility of masked pretraining but couple the objective with specialized mechanisms for sensor heterogeneity.

Contrastive and autoregressive objectives have also been explored in EEG, although less extensively than masked prediction. \citet{banville2021ssl} examined relative positioning, temporal shuffling, and contrastive predictive coding as self-supervised tasks for clinical EEG, illustrating several ways in which temporal structure can provide supervision without annotations. For consumer wearable EEG, \citet{niu2025muse} used subject-level contrastive learning to capture inter-subject variability, following evidence that cross-session participant pairing can preserve important subject-dependent features in wearable EEG and other biosignals~\citep{abbaspourazad2024}. NeuroLM~\citep{jiang2025neurolm} provides an EEG-specific formulation in which embeddings from a frozen vector-quantized encoder are processed using multi-channel next-token prediction.

Although all three objective families have been applied to EEG, differences in training data, channel layouts, architectures, and evaluation protocols prevent their effects from being isolated through cross-paper comparison. Recent surveys catalogue the available methods but leave this relationship unresolved~\citep{weng2025eegssl}. Recent benchmarks compare independently developed EEG foundation models under matched fine-tuning pipelines \citep{xiong2026eegfmbench,lee2025capable}, where training data, tokenization, and architecture vary together with the objective. A controlled comparison combining downstream evaluation with an analysis of established EEG features is therefore needed to determine how the objectives shape learned representations and how these differences relate to performance across tasks.

Based on this literature, we compare three EEG pretraining formulations: NeuroLM-style AR~\citep{jiang2025neurolm} for prediction across time, LaBraM-style MAE~\citep{jiang2024labram} for predicting masked EEG tokens, and subject-level contrastive learning (SLCL) for aligning recordings from the same participant across sessions~\citep{niu2025muse,abbaspourazad2024}. We retain NeuroLM's EEG autoregressive task without its language components, replace LaBraM's raw-patch inputs with frozen tokenizer features, and train SLCL on the same features. All three formulations share a frozen tokenizer and GPT-2 backbone architecture \citep{radford2019gpt2}, while retaining their respective prediction, masking, and pairing procedures. Each formulation also retains its native attention mask, causal for AR and bidirectional for MAE and SLCL. We therefore compare complete pretraining formulations and use untrained backbones with matching masks to separate architectural effects.

We train each formulation with a 306\,M-parameter backbone on a 50{,}894-hour four-channel meditation and sleep EEG corpus.
Using matched frozen-representation evaluation protocols, we assess sleep staging, Hori staging, age regression, gender classification, inter-subject variability (ISV), and sleep-onset trajectory prediction (SOTP) on consumer EEG, alongside the public clinical EEG benchmarks TUAB and TUEV. We further
test whether objective-specific strengths persist after low-rank adaptation
(LoRA) fine-tuning. To understand how these task capabilities develop, we compare trained and untrained backbones across layers, identifying where pretraining improves downstream performance. We then remove linear associations with established EEG features at each layer to examine their contribution to task performance and determine which learned gains persist after erasure. Our contributions
are as follows:\enlargethispage{2\baselineskip}
\begin{itemize}[leftmargin=*,topsep=0pt,itemsep=2pt,parsep=0pt]
    \item \textbf{Controlled comparison of pretraining objectives.} We compare AR, MAE, and SLCL across eight tasks under shared conditions, with both linear probing and LoRA fine-tuning.
    \item \textbf{Layer-wise representation analysis.} We examine how task and pretraining
    objective affect downstream performance across model depth.
    \item \textbf{EEG feature reliance.} We test how downstream predictions rely on established spectral, spatial, and temporal EEG features, and what pretraining adds beyond them.
\end{itemize}
\section{Methods}
\label{sec:method}
\begin{figure}[!htbp]
  \centering
  \includegraphics[width=0.90\linewidth,
    height=0.35\textheight,
    keepaspectratio]{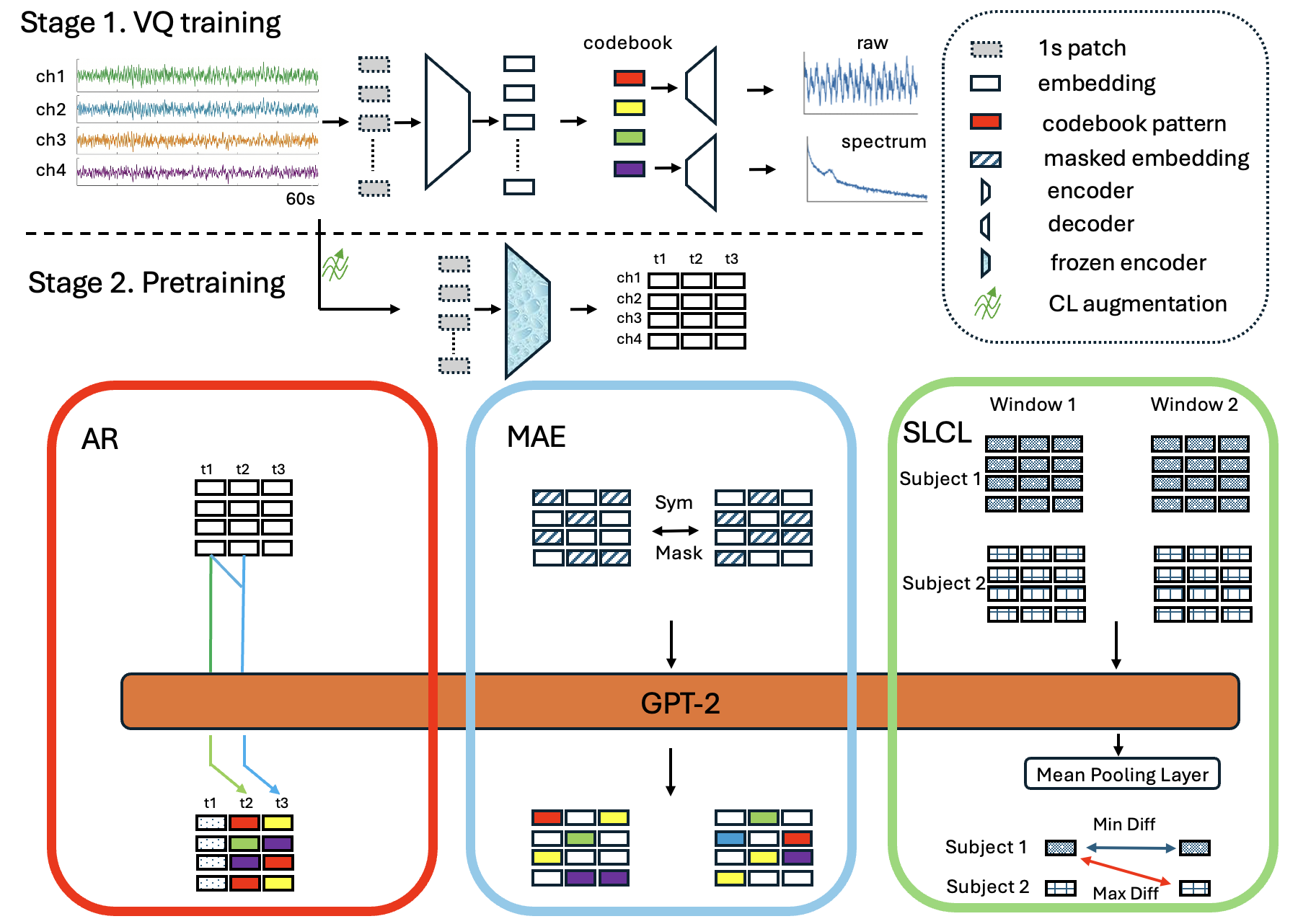}
  \caption{\textbf{Two-stage architecture and the three pretraining objectives.}
  Stage~1 segments 60~s four-channel EEG windows into one-second single-channel
  patches and trains a vector-quantized tokenizer to reconstruct each patch's
  waveform and Fourier magnitude. The encoder and codebook are then frozen.
  Stage~2 passes the encoder features to a shared GPT-2 backbone trained with
  autoregressive prediction (AR), masked autoencoding (MAE), or subject-level
  contrastive learning (SLCL), shown in the three lower panels.}
  \label{fig:architecture}
\end{figure}

We use a two-stage framework to compare AR, MAE, and SLCL with a common
input representation and backbone architecture. Stage~1 trains a
vector-quantized tokenizer, whose encoder and codebook are then frozen.
Stage~2 trains a GPT-2 backbone under each objective using the same
encoder features. Figure~\ref{fig:architecture} summarizes the framework.

\paragraph{Notation.} Let $\mathbf{X} \in \mathbb{R}^{C \times T}$ denote a multi-channel EEG window
with $C = 4$ channels and $T$ time samples at sampling rate $f_s =
128$\,Hz. We segment $\mathbf{X}$ into non-overlapping single-channel patches $\{x_i \in
\mathbb{R}^{P}\}_{i=1}^{N}$ with patch length $P = 128$ samples (one second of signal), the total
token count is $N = C\,T/P$. For the 60\,s windows used throughout pretraining, $T = 7680$ and $N =
240$.

\subsection{Stage 1: Vector-Quantized EEG Tokenizer}
\label{sec:vq}

The tokenizer follows NeuroLM and LaBraM
\citep{jiang2024labram,jiang2025neurolm}. A Transformer maps each patch to a
128-dimensional vector, assigns it to the nearest of 1{,}024 cosine-normalized
codebook entries, and reconstructs its waveform and Fourier magnitude. Its
VQ-VAE objective is
\begin{equation}
\mathcal{L}_{\mathrm{VQ}} = \sum_{i=1}^{N}\Big[
\big\|o_i^t - x_i\big\|_2^2
+ \big\|o_i^f - \phi_i\big\|_2^2
+ \big\|\mathrm{sg}\!\big(\ell_2(q_i)\big)
  - \ell_2(u_{z_i})\big\|_2^2
+ \big\|\ell_2(q_i)
  - \mathrm{sg}\!\big(\ell_2(u_{z_i})\big)\big\|_2^2
\Big],
\label{eq:vq-loss}
\end{equation}
Here, $x_i$ and $\phi_i$ are the waveform and Fourier-magnitude
targets for patch $i$, and $o_i^t$ and $o_i^f$ are the corresponding
decoder predictions. The encoder output $h_i\in\mathbb{R}^{768}$
is projected to $q_i\in\mathbb{R}^{128}$ for quantization, with
$z_i$ denoting the selected codebook index and
$u_{z_i}\in\mathbb{R}^{128}$ its embedding.
The operator $\ell_2(\cdot)$ denotes unit-length normalization,
$\mathrm{sg}(\cdot)$ stops gradients, and $N$ is the number of patches.
The codebook uses exponential moving-average updates
\citep{vandenoord2017vqvae}.
The encoder attends across all $N$ patches, giving each feature $h_i$ access to the full window. The same trained encoder and codebook are frozen and reused in
every Stage-2 run.

\subsection{Stage 2: Shared Backbone, Three Objectives}
\label{sec:backbone}

All three formulations use the same GPT-2 architecture with 305.7\,M
parameters and 24 blocks. Each backbone receives the continuous feature
sequence $h_{1:N} \in \mathbb{R}^{N \times D_e}$ from the frozen encoder,
where $D_e = 768$. AR predicts subsequent codebook indices, MAE predicts
indices at masked positions, and SLCL contrasts pooled representations
of augmented recordings from the same participant.

Each objective is trained on the full corpus for
50 epochs using AdamW, a batch size of 1{,}024, and a cosine learning-rate
schedule with a peak learning rate of $6\times10^{-4}$. This design matches training exposure and schedule across
objectives, without equalizing computational cost or requiring a common
convergence criterion. Each run is repeated with three seeds. Full hyperparameters are reported in Appendix~\ref{app:hparams}.

\textbf{Autoregressive Pretraining.}
AR follows NeuroLM's multi-channel autoregressive formulation,
predicting the next time step's EEG codebook indices from preceding
encoder features~\citep{jiang2025neurolm}. The frozen tokenizer
produces a continuous feature and a discrete codebook index for
each one-second channel patch. The backbone receives the continuous
features, while the indices serve as prediction targets.
A stair-stepping attention mask allows each backbone token at
time $t$ to attend to features from all channels up to and including
$t$, then predict its own channel's codebook index at $t+1$.
Training minimizes the next-time-step cross-entropy:
\begin{equation}
\mathcal{L}_{\mathrm{AR}}
= -\sum_{t=1}^{S-1}\sum_{c=1}^{C}
\log p_{\theta}\!\left(z_{c,t+1}\mid h_{1:C,1:t}\right),
\label{eq:ar-loss}
\end{equation}
where $C=4$ is the number of channels, $S$ is the number of
one-second time steps, $z_{c,t+1}$ is the target codebook index
for channel $c$ at time $t+1$, and $h_{1:C,1:t}$ denotes the
encoder features at positions up to time $t$ across all channels.
The predictor, parameterized by $\theta$, assigns probabilities
over the 1{,}024 codebook entries. Our AR variant retains only EEG
next-token prediction, omitting NeuroLM's text branch, merged EEG
and text vocabulary, and EEG--text alignment loss.

\textbf{Masked Autoencoder Pretraining.}
MAE follows the masked EEG modelling formulation of
LaBraM~\citep{jiang2024labram}, predicting codebook indices at masked
positions from the visible context (Figure~\ref{fig:architecture}, MAE panel),
but operates on frozen Stage-1 encoder features rather than raw EEG patches,
unlike the original LaBraM. We
sample a mask $M \subset \{1, \dots, N\}$ uniformly without replacement
from the channel--time positions, with $|M| = \lfloor 0.5 N \rfloor$, and replace the features at masked positions with a learnable embedding
$e_{\mathrm{[MASK]}} \in \mathbb{R}^{D_e}$, yielding a corrupted sequence
$\tilde h_{1:N}$. The backbone processes this corrupted sequence and predicts
the tokenizer's codebook indices at the masked positions, where the
cross-entropy loss is evaluated. Following LaBraM, a second pass uses the
complementary mask $\bar M$, yielding $\tilde h'_{1:N}$ and making the
previously visible positions prediction targets. Both passes reuse the same
tokenizer targets, and their losses are summed:
\begin{equation}
\mathcal{L}_{\mathrm{MAE}} = -\sum_{i \in M} \log p_\theta\!\big(z_i \mid \tilde h_{1:N}\big)
\;-\; \sum_{i \in \bar M} \log p_\theta\!\big(z_i \mid \tilde h'_{1:N}\big),
\label{eq:mae-loss}
\end{equation}

\textbf{Subject-Level Contrastive Learning Pretraining.}
We adopt subject-level contrastive learning following evidence that
participant-level pairing improves age and sex prediction over segment-level
pairing in wearable EEG~\citep{niu2025muse}, consistent with findings on
demographic and physiological targets in PPG and ECG~\citep{abbaspourazad2024}.
Positive pairs consist of 60\,s windows from different sessions of the
same participant, while windows from other participants serve as negatives.
Each window randomly receives one raw-signal augmentation: temporal masking,
amplitude scaling, additive noise, or a time shift. Backbone outputs
are mean-pooled and $\ell_2$-normalized to obtain a window embedding $g$.
Let $g_1^i$ and $g_2^i$ denote the embeddings of the two augmented
windows from participant $i$. Following
\citet{niu2025muse,abbaspourazad2024}, we combine a symmetric
contrastive loss with KoLeo regularization~\citep{sablayrolles2019koleo}:
\begin{equation}
\mathcal{L}_{\mathrm{CL}}=-\frac{1}{2B}\!\sum_{a\ne b}\sum_{i=1}^{B}
 \log\frac{\exp(\mathrm{sim}(g_a^i,g_b^i)/\tau)}
 {\sum_{j=1}^{B}\exp(\mathrm{sim}(g_a^i,g_b^j)/\tau)}
-\frac{\lambda_{\mathrm{KL}}}{2B}\!\sum_{a=1}^{2}\sum_{i=1}^{B}
 \log\min_{j\ne i}\|g_a^i-g_a^j\|_2^2,
\label{eq:cl-loss}
\end{equation}
where $(a,b)\in\{(1,2),(2,1)\}$, $\tau=0.05$, and
$\lambda_{\mathrm{KL}}=10^{-5}$. Exact augmentation ranges and implementation
details are in Appendix~\ref{app:hparams}.

\subsection{Layer-wise Feature Erasure}
\label{sec:methods-reliance}
\looseness=-1 We examine how downstream performance depends on linear associations
between learned representations and established EEG features, and how this
dependence varies across objectives and layers.

\textbf{EEG features.} We compute six families of features from the EEG windows
of each task: band power, spectral shape \citep{donoghue2020spectra}, coherence
\citep{halliday1995framework}, $\alpha$-peak frequency, $\alpha$ asymmetry
\citep{smith2017asymmetry,hashemi2016population}, and power trends
\citep{abbaspoor2026drift}. These are among the handcrafted features most widely
used across EEG tasks, and each has an established physiological interpretation.
Definitions are given in Appendix~\ref{app:features}.

\textbf{Feature erasure.} At each layer, we train a linear probe on
frozen representations and measure held-out task performance, except for ISV, which keeps nearest-neighbour
retrieval. We then apply
LEACE \citep{belrose2023leace}, an affine transformation that eliminates
empirical cross-covariance with selected EEG features while minimizing
mean-squared distortion of the representations. The eraser is fitted only on
training participants, and the probe is evaluated after erasure without
refitting. The performance decrease measures
sensitivity to removing these linear associations. Because feature families are correlated,
their individual erasure effects need not sum to the joint effect. For every
subset of available families, we therefore fit one eraser jointly to all its
variables. Exact Shapley values \citep{shapley1953value} average each family's
marginal effect over all subsets of the other families, allocating the joint
performance loss among them (Appendix~\ref{app:reliance}).

\textbf{Untrained reference.} We repeat the analysis with randomly initialized
backbones that share the pretrained tokenizer and architecture, using causal
attention for AR and bidirectional attention for MAE and SLCL. Probes and erasers
are fitted separately using the same data splits. Before erasure, the
difference between the trained and untrained scores is the overall gain from
pretraining. After erasure, the same difference is the part of this gain that
remains after removing linear associations with the erased features.

\section{Experimental Setup}
\label{sec:setup}
\label{sec:experiments}

\textbf{Datasets.}  We use non-public consumer EEG datasets for pretraining and in-domain evaluation, and public clinical EEG datasets for external evaluation. All consumer EEG was recorded with the Muse 2 and Muse S
headbands (InteraXon Inc., Toronto, Canada), which share the same four-electrode layout (TP9, AF7, AF8, TP10)
and a native sampling rate of 256~Hz. The datasets were collected in compliance with the privacy policy agreed
upon by users, ensuring informed consent regarding the use of EEG data for scientific research. All data were
de-identified and analysed retrospectively. Pretraining used two
large-scale unlabelled datasets of meditation and sleep sessions totalling 50{,}894 hours of EEG. Downstream evaluation used six
supervised tasks covering sleep staging, Hori staging~\citep{strauss2022drowsiness}, age regression, gender classification,
inter-subject variability (ISV), and sleep-onset trajectory prediction (SOTP), summarized in Table~\ref{tab:datasets}
and detailed in Appendix~\ref{app:datasets}. SOTP forecasts the change in theta- and alpha-band power 1, 2, and 5
minutes after a 60~s EEG window. Participants in the consumer EEG evaluation sets
are excluded from pretraining. To test transfer beyond the source
corpus, we additionally evaluate on publicly available TUAB (binary abnormality detection) and
TUEV (six-class event classification).
For each external dataset, we construct a four-channel montage approximating the Muse channel layout using six
available electrodes referenced to a synthetic frontal signal
(exact mapping provided in Appendix~\ref{app:public-protocol}).

\begin{table}[!htbp]
  \caption{Pretraining and consumer-EEG downstream datasets.}
  \label{tab:datasets}
  \centering
  \small
  \setlength{\tabcolsep}{2.5pt}
  \begin{tabular}{lrrrrrll}
    \toprule
    Dataset & Sessions & Win/sess & Window len. & Mean dur.\ & Total EEG & Type & Metric \\
    \midrule
    \multicolumn{8}{l}{\textit{Pretraining}} \\
    Meditation & 149{,}429 & 10  & 60~s & 11.7\,min & 29{,}138\,h & unsupervised & --- \\
    Sleep      & 2{,}754   & 300 & 60~s & 7.9\,h    & 21{,}756\,h & unsupervised & --- \\
    \midrule
    \multicolumn{8}{l}{\textit{Downstream, consumer EEG}} \\
    sleep      & 355       & 250 & 30~s & 7.0\,h    & 2{,}485\,h  & 5-class    & $\kappa$ $\uparrow$        \\
    hori       & 85        & 250 & 10~s & 6.5\,h    & 553\,h      & 9-class    & $\kappa$ $\uparrow$        \\
    agereg     & 4{,}149   & 10  & 60~s & 13.6\,min & 940\,h      & regression & MAE\,(yr) $\downarrow$     \\
    gender     & 4{,}188   & 10  & 60~s & 13.6\,min & 949\,h      & binary     & bal.\ acc.\ $\uparrow$     \\
    ISV        & 3{,}310   & 5   & 60~s & 10.4\,min & 574\,h      & 662-class  & top-1 (KNN) $\uparrow$     \\
    SOTP       & 540       & 139 & 60~s & 17.5\,min & 158\,h      & regression & $R^2$ $\uparrow$ \\
    \bottomrule
  \end{tabular}
\end{table}

\looseness=-1 \textbf{Preprocessing and sampling.} Pretraining and consumer-EEG downstream
recordings undergo notch filtering at 50 and 60~Hz, bandpass filtering at
0.1--49~Hz, and resampling to 128~Hz. Pretraining samples 60~s windows
uniformly from each session. Downstream window lengths follow the task
annotations, with 30~s for sleep, 10~s for Hori, and 60~s for age, gender,
ISV, and SOTP. TUAB and TUEV recordings undergo montage conversion, line-noise
notch filtering, 0.1--49~Hz bandpass filtering, and resampling to 128~Hz
before window extraction. TUAB recordings are divided into non-overlapping
10~s windows from the start of each recording, discarding incomplete tails.
TUEV supplies one 5~s window centred on each annotated event, allowing
windows to overlap. Dataset construction and sampling details are provided
in Appendix~\ref{app:datasets}.

\looseness=-1 \textbf{Frozen-representation evaluation.} We evaluate the pretrained
representations against two baselines: VQ-only, which uses the frozen
Stage-1 encoder without backbone pretraining, and bandpower, which uses
handcrafted spectral features (Appendix~\ref{app:bandpower}).
For VQ-only, each window embedding is obtained by mean-pooling the VQ encoder’s final-layer outputs. For the three pretrained models, we instead pool the corresponding backbone’s final-layer outputs.

For consumer-EEG classification tasks, we fit logistic regression probes,
while age prediction and SOTP use ridge regression. Using the metrics in Table~\ref{tab:datasets}, we estimate performance with five-fold subject-disjoint cross-validation and nested validation. In each iteration, four
outer folds are split 80/20 by participant to select regularization, and the
remaining fold is held out for testing. ISV uses five sessions from each of
662 participants. Each session
serves once as the query, with the other four forming the gallery,
yielding five evaluation folds. Each query window is assigned to its nearest gallery
participant by cosine similarity, giving chance accuracy of
$1/662\approx0.15\%$. We report means and population standard deviations
across folds, with full probe settings in Appendix~\ref{app:consumer-protocol}.

For TUAB and TUEV, we retain the dataset-provided test partitions, following
the fixed-test evaluation used by REVE~\citep{ouahidi2025reve}. The remaining
participants are divided into training and validation sets in ratios of
80/20 for TUAB and 90/10 for TUEV. We train a single fully connected layer preceded by dropout on frozen,
mean-pooled embeddings using cross-entropy loss, with validation balanced
accuracy guiding learning-rate scheduling and early stopping. Performance is reported
as mean balanced accuracy and population standard deviation over 10 probe
seeds, evaluated on individual TUAB windows or TUEV events. Full training
settings and differences from published protocols are given in
Appendix~\ref{app:public-protocol}.

\textbf{LoRA fine-tuning.} To evaluate transfer after adapting the backbone,
we apply rank-8 LoRA to the attention projections in every block of the
three models, keeping the Stage-1 tokenizer frozen. Learning rate,
training duration, and adapter dropout are selected on validation data for
each model and task. Sleep, Hori, age, gender, and SOTP use participant-grouped five-fold
cross-validation, while TUAB and TUEV use fixed splits and five seeds. ISV uses frozen
nearest-neighbour evaluation and is not included in fine-tuning.
Task-specific splits and training details are provided in
Appendix~\ref{app:finetune}.

\looseness=-1 \textbf{Layer-wise analysis.} We evaluate all eight tasks at every layer of the
trained and untrained backbones, before and after feature erasure
(Figures~\ref{fig:task-depth} and~\ref{fig:reliance-atlas}). A separate readout
is fitted at each layer, using regularized
logistic regression for classification and ridge regression for age and SOTP,
while ISV retains nearest-neighbour retrieval. Regularization is selected on
validation participants, and test participants are excluded from fitting and
selection. Evaluation pools are dedicated and participant-disjoint,
including held-out participants for ISV, so scores are not directly
comparable with Table~\ref{tab:linear-probing}. Erasure details are in
Appendix~\ref{app:reliance}.

\looseness=-1 \textbf{Pretraining seeds.} Each objective is pretrained with three random seeds. For AR, MAE, and SLCL,
Table~\ref{tab:linear-probing} and Figure~\ref{fig:task-depth} report the mean and population standard deviation
across the three pretraining runs. The bandpower and VQ-only baselines involve no backbone pretraining, and their
standard deviations are computed across evaluation folds, or across probe seeds for TUAB and TUEV. The
feature-erasure analysis (Figure~\ref{fig:reliance-atlas}) and the appendix experiments use one pretraining run
per objective.

\section{Results}
\label{sec:results}

\subsection{Downstream Evaluation}
\label{sec:res-linear}

\textbf{Linear probing.} The shared tokenizer already supports better
downstream performance than handcrafted bandpower features on all eight
tasks (Table~\ref{tab:linear-probing}). Further backbone pretraining
improves on this baseline in different ways: AR and MAE improve sleep,
age, gender, TUAB, and TUEV performance, while SLCL produces the largest ISV
gain, increasing top-1 accuracy from 0.243 to 0.502. None of
the objectives substantially improves Hori performance. SLCL does not improve gender classification
(0.641 versus 0.642 for VQ-only) and performs worse than VQ-only on TUEV (0.400 versus 0.439).
On SOTP, only AR scores above VQ-only, by a small margin (0.490 versus 0.482), while MAE and SLCL score below it.

\paragraph{LoRA fine-tuning.}
\label{sec:res-lora}
LoRA fine-tuning improves AR and MAE on every task (Table~\ref{tab:linear-probing}). SLCL improves on
TUAB, TUEV, and SOTP, with a marginal gain on Hori (0.280 to 0.284), and ranks last on every task. Fine-tuning also removes most of the advantages that AR held
under frozen probing: MAE overtakes AR on sleep staging (0.686 versus 0.679) and on SOTP (0.556 versus 0.533),
where it had trailed by 0.051. Hori is the only task on which AR remains ahead, by 0.006. MAE therefore has the
highest score on six of the seven fine-tuned tasks, making it the most broadly effective objective.

\begin{table}[!htbp]
  \caption{Downstream performance at the final layer. For AR, MAE, and SLCL, values are the mean $\pm$ population
  standard deviation over three pretraining seeds. For bandpower and VQ only, values are
  from a single run, with the population standard deviation over five folds (ten probe seeds for TUAB and TUEV).
  Bold and underline indicate the best and second-best of the three objectives per task within each
  evaluation block. A dash indicates an unevaluated setting.}
  \label{tab:linear-probing}
  \centering
  \small
  \setlength{\tabcolsep}{2.5pt}
  \resizebox{\linewidth}{!}{%
  \begin{tabular}{lcccccccc}
    \toprule
    Model & Sleep & Hori & Age & Gender & ISV & TUAB & TUEV & SOTP \\
          & $\kappa$ $\uparrow$ & $\kappa$ $\uparrow$ & MAE (yr) $\downarrow$ & bal.\ acc.\ $\uparrow$ & top-1 $\uparrow$ & bal.\ acc.\ $\uparrow$ & bal.\ acc.\ $\uparrow$ & $R^2$ $\uparrow$ \\
    \midrule
    Bandpower & 0.497$_{\pm 0.016}$ & 0.272$_{\pm 0.020}$ & 9.22$_{\pm 0.24}$ & 0.631$_{\pm 0.004}$ & 0.196$_{\pm 0.009}$ & 0.739$_{\pm 0.002}$ & 0.384$_{\pm 0.012}$ & 0.377$_{\pm 0.019}$ \\
    VQ only & 0.600$_{\pm 0.012}$ & 0.304$_{\pm 0.021}$ & 8.80$_{\pm 0.12}$ & 0.642$_{\pm 0.003}$ & 0.243$_{\pm 0.004}$ & 0.747$_{\pm 0.005}$ & 0.439$_{\pm 0.015}$ & 0.482$_{\pm 0.024}$ \\
    \midrule
    \multicolumn{9}{l}{\textit{Linear probing}} \\
    AR & \textbf{0.667$_{\pm 0.001}$} & \textbf{0.311$_{\pm 0.002}$} & \underline{8.06$_{\pm 0.01}$} & \underline{0.678$_{\pm 0.002}$} & 0.200$_{\pm 0.002}$ & \underline{0.768$_{\pm 0.000}$} & \underline{0.470$_{\pm 0.008}$} & \textbf{0.490$_{\pm 0.001}$} \\
    MAE & \underline{0.660$_{\pm 0.027}$} & \underline{0.299$_{\pm 0.012}$} & \textbf{7.95$_{\pm 0.34}$} & \textbf{0.709$_{\pm 0.014}$} & \underline{0.249$_{\pm 0.047}$} & \textbf{0.772$_{\pm 0.006}$} & \textbf{0.509$_{\pm 0.030}$} & \underline{0.439$_{\pm 0.014}$} \\
    SLCL & 0.624$_{\pm 0.005}$ & 0.280$_{\pm 0.002}$ & 8.52$_{\pm 0.02}$ & 0.641$_{\pm 0.002}$ & \textbf{0.502$_{\pm 0.013}$} & \underline{0.768$_{\pm 0.003}$} & 0.400$_{\pm 0.002}$ & 0.351$_{\pm 0.004}$ \\
    \midrule
    \multicolumn{9}{l}{\textit{LoRA fine-tuning}} \\
    AR & \underline{0.679$_{\pm 0.004}$} & \textbf{0.317$_{\pm 0.007}$} & \underline{7.93$_{\pm 0.02}$} & \underline{0.693$_{\pm 0.000}$} & -- & \underline{0.804$_{\pm 0.001}$} & \underline{0.492$_{\pm 0.008}$} & \underline{0.533$_{\pm 0.002}$} \\
    MAE & \textbf{0.686$_{\pm 0.015}$} & \underline{0.311$_{\pm 0.008}$} & \textbf{7.48$_{\pm 0.39}$} & \textbf{0.732$_{\pm 0.014}$} & -- & \textbf{0.812$_{\pm 0.004}$} & \textbf{0.527$_{\pm 0.020}$} & \textbf{0.556$_{\pm 0.003}$} \\
    SLCL & 0.605$_{\pm 0.007}$ & 0.284$_{\pm 0.008}$ & 8.53$_{\pm 0.04}$ & 0.632$_{\pm 0.006}$ & -- & 0.791$_{\pm 0.002}$ & 0.418$_{\pm 0.006}$ & 0.423$_{\pm 0.042}$ \\
    \bottomrule
  \end{tabular}}
\end{table}

\subsection{Layer-wise Task Performance}
\label{sec:res-layer}
\begin{figure}[!t]
  \centering
  \includegraphics[width=0.97\linewidth]{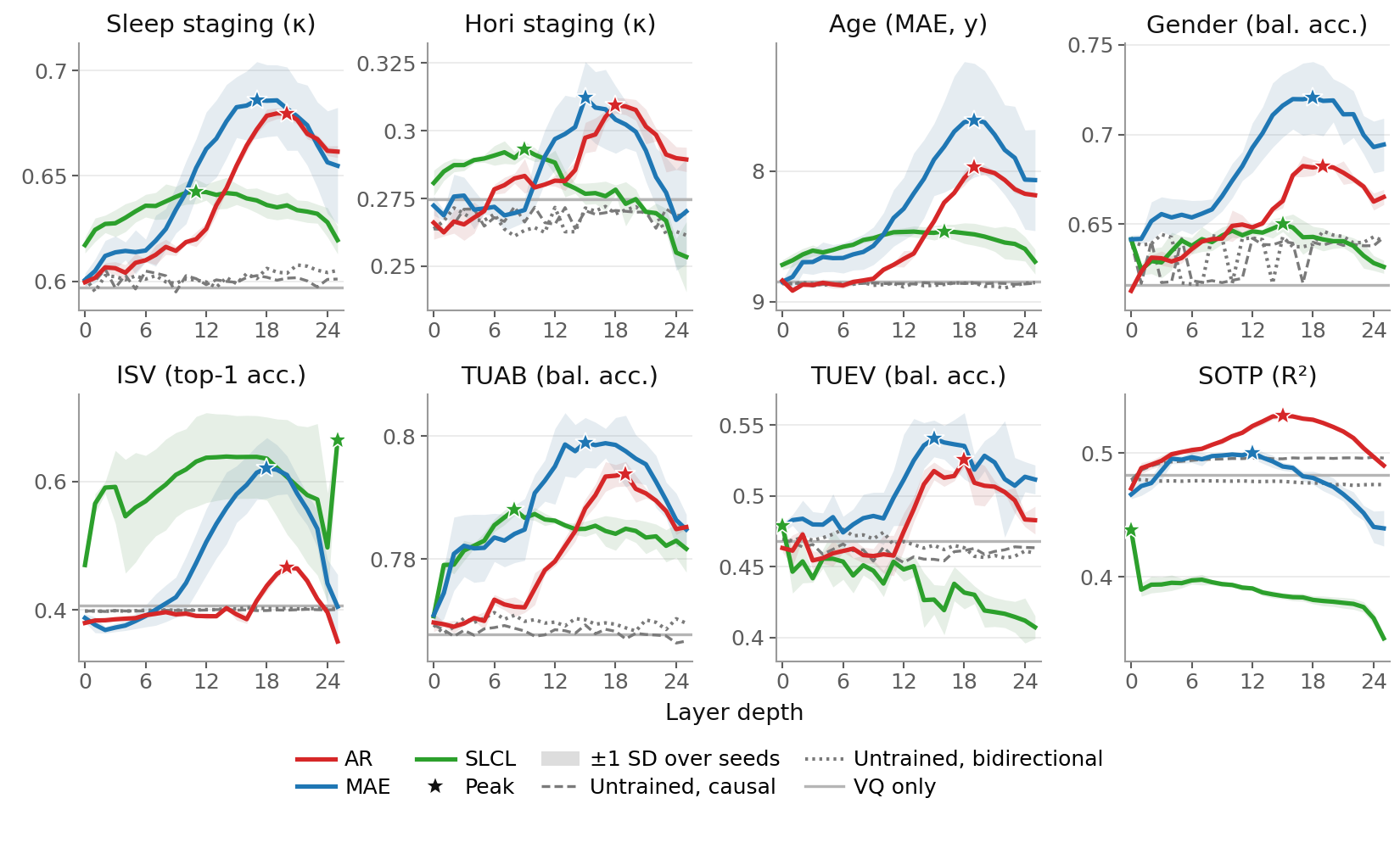}
  \caption{\textbf{Downstream task performance across layers.}
  AR, MAE, and SLCL are compared with untrained causal and bidirectional
  backbones and the tokenizer alone (VQ only). Coloured lines show the mean over three
  pretraining seeds, and shaded bands $\pm$1 population standard deviation across seeds.}
  \label{fig:task-depth}
\end{figure}

The frozen-representation results in Table~\ref{tab:linear-probing} evaluate the backbone outputs,
but task-relevant information may be more accessible at intermediate layers. We therefore evaluate
all eight tasks across depth, comparing each pretrained model with an attention-matched untrained
backbone and the tokenizer alone (Figure~\ref{fig:task-depth}). The following comparisons use the
three-seed mean curves and their observed peaks.

\textbf{Pretraining gains depend on the task.} On sleep, Hori, ISV, TUAB, and TUEV,
untrained scores remain within 0.016 of the tokenizer at every layer, whereas pretrained models
can develop larger improvements. Across all eight tasks, 22 of the 24 objective--task pairs
outperform their matched untrained reference at one or more layers. The exceptions are SLCL on
TUEV and SOTP, which remain below the reference from the first transformer layer onward.
Thus, pretraining can improve or reduce downstream performance under the same evaluation protocol.

\textbf{Gains emerge at objective-specific depths.} On tasks that benefit from pretraining,
SLCL's gains are evident in the early layers, MAE's develop in the middle layers, and AR's
appear later. Peak task scores follow a similar ordering: SLCL peaks at layers 8--16 on its improving tasks
except ISV, where it peaks at the output. MAE peaks at layers 12--19, and AR at layers 15--20.
AR's peak occurs later than MAE's on seven tasks and at the same layer on age prediction.

\textbf{Final-layer evaluation can understate representation quality.} Of the 22 curves
with a positive pretraining gain, 21 attain their highest score at an intermediate layer
(layers 8--20). SLCL on ISV is the exception. The decline toward the output differs across
objectives: MAE's peak-to-output decrease exceeds AR's on seven of eight tasks. Within the
layer-wise evaluation, MAE has the highest observed peak score on six tasks, including small
numerical leads over AR on sleep (0.686 versus 0.680 $\kappa$) and Hori
(0.312 versus 0.309 $\kappa$). These findings support selecting the pretraining objective
and representation layer jointly for each downstream task.

\subsection{Layer-wise Feature Erasure}
\label{sec:res-erasure}
\label{sec:res-access}
\label{sec:res-atlas}
\begin{figure}[!t]
  \centering
  \includegraphics[width=0.97\linewidth]{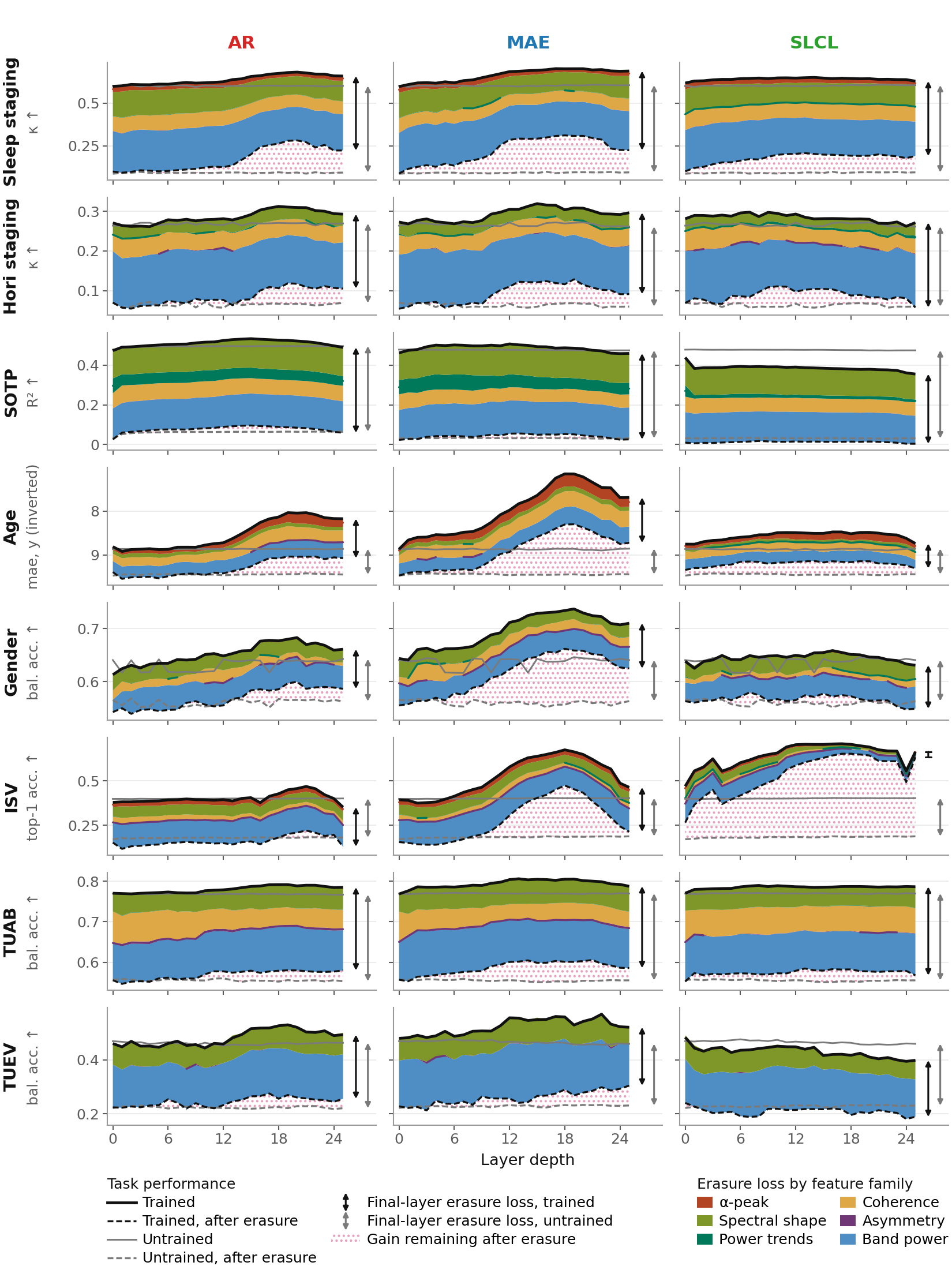}
  \caption{\textbf{Task performance before and after feature erasure across layers.}
  Rows are tasks and columns are objectives. Solid lines show task performance, and dashed lines show
  performance after erasing all available feature families, for trained backbones (black) and untrained
  backbones with matching attention masks (grey). The distance between the solid and dashed black lines is
  the erasure loss, which the coloured bands divide among the feature families by Shapley allocation. Pink
  dotted regions show the gain remaining after erasure, where the trained backbone stays above the
  untrained one. Arrows mark the erasure loss at the final layer.}
  \label{fig:reliance-atlas}
\end{figure}

Figure~\ref{fig:reliance-atlas} evaluates how task performance changes after removing
linear associations with classical EEG features. Joint erasure measures the overall effect,
while Shapley allocations distribute the resulting loss among feature families.

\textbf{Different tasks rely on different EEG features.} Band power receives the largest average
share of the positive Shapley allocations on every task, with particularly large shares on
sleep and Hori staging. Age prediction also draws substantially on $\alpha$-peak frequency
and coherence. These patterns are consistent with established spectral correlates of sleep
and spatial correlates of age \citep{vallat2021sleep,banville2024age}. Appreciable allocations
to power trends are concentrated on SOTP, where they are smaller for SLCL than for AR and MAE.

\textbf{The three objectives draw a similar linear contribution from classical EEG features.} Removing linear
associations with these features causes similar performance drops in trained and untrained
models on most tasks. However, compared with their untrained references,
SLCL relies less on these associations for ISV, while AR and MAE rely more on them for age prediction.

\textbf{Classical EEG features provide a stable foundation, while deeper layers add task capabilities.}
Early layers depend heavily on these features. For example, joint erasure reduces sleep-staging
performance from approximately 0.6 to 0.1 $\kappa$. Yet this contribution remains roughly constant as performance
improves toward the best layer, reflected in the similar height of the coloured bands in
Figure~\ref{fig:reliance-atlas} for 18 of the 22 pairs that benefit from pretraining. Most of the improvement
therefore appears in the performance retained after erasure: the trained models' dashed black lines rise, while
the untrained references' dashed grey lines remain largely flat. The growing gap between them, shown in pink,
captures the additional benefit of pretraining after removing these linear associations. Consistent with
Section~\ref{sec:res-layer}, this benefit emerges early for SLCL, in the middle layers for MAE, and later for AR.

\section{Discussion}
\label{sec:discussion}

Under shared data, tokenizer, and architecture, each objective performs best on the kind of task that its
pretext task rewards, and at matched pretraining compute the leading objective is unchanged on most tasks
(Appendix~\ref{app:rev-compute}). MAE reconstructs masked content from its context and transfers most broadly. It leads age
prediction, gender classification, and EEG event classification, stays close to AR on sleep and Hori staging, and
after LoRA fine-tuning has the highest score on every fine-tuned task except Hori staging. A plausible reason is
that EEG is non-stationary: to fill in a masked segment from its context, the model must describe the signal as it
is at each moment, and many tasks can use this description. This breadth suggests masked reconstruction as a
default pretext task for EEG. AR and SLCL have narrower strengths. AR predicts the future from the past and leads
SOTP under frozen probing. SLCL aligns recordings of the same participant and leads ISV, and its advantage
persists across nights within the same sleep stage (Appendix~\ref{app:rev-cross-night}), showing that it keeps
subject-specific information within a physiological state.

Specialization can also reduce a representation's usefulness. On TUEV and SOTP, SLCL performs worse than the
corresponding untrained backbone from the first transformer layer onward. Together with its lower dependence on
power trends for SOTP, this suggests that aligning recordings of the same participant may suppress changes within
a participant that event classification and forecasting draw on. Separating participants also does not require
the attributes they share with others: SLCL adds little on age and gender, where MAE performs best. This pattern
is specific to the chosen pairing rule, as other contrastive designs may emphasize different information
\citep{tian2020views,banville2021ssl}.

The choice of layer changes how the objectives compare. Wherever pretraining helps, the best score is almost
always at an intermediate layer, consistent with related time-series findings \citep{feofanov2025mantis}. The gains
develop at different depths: early for SLCL, in the middle layers for MAE, and later for AR, whose scores peak
later than MAE's on seven of the eight tasks. The final layer therefore does not represent the objectives equally.
At its best layer, MAE has the highest score on six tasks and approaches the leading objective on the other two
(Figure~\ref{fig:task-depth}). On ISV, it approaches SLCL at intermediate layers, but the gap widens from 0.043 to
0.259 at the output, so a final-layer comparison understates the subject-specific information that MAE learns. On
SOTP, AR exceeds its untrained backbone at intermediate layers but not at the output. Evaluating intermediate
layers therefore reveals strengths that the final layer alone would miss.

These strengths are built on a shared foundation. Classical spectral, spatial, and temporal features support
performance in trained and untrained backbones alike: each task depends on the features that the literature links
to it, and on most tasks removing linear associations with them lowers trained and untrained scores by similar
amounts. Trained models nevertheless retain task-performance advantages after this removal, and these advantages
grow with depth. In the early layers, most of the performance is sensitive to the erasure. In deeper
layers, trained backbones usually outperform untrained ones after erasure. This remaining gain emerges from
the first layer for SLCL on ISV, in the middle layers for MAE, and later and to a smaller extent for AR. MAE retains
the largest gain on age and gender, which no pretext task predicts.

\section{Conclusion}
\label{sec:conclusion}

This controlled comparison shows that the pretraining objective shapes both the tasks that an EEG
representation supports and the depth at which this support develops. These findings support choosing the
objective and layer jointly for each downstream task. They favour intermediate MAE representations for broad use,
SLCL outputs when subject-specific information is required, and intermediate AR representations for temporal
prediction from frozen representations. Selecting the layer on development data is a first step, and learned
layer combinations are left for future work.

\phantomsection\label{sec:limitations}
Several limitations constrain the scope of these findings. We compare three specific formulations, each with
its native attention mask and targets, and alternative prediction, masking, or pairing designs may produce
different results within each objective family. The shared reconstruction-trained tokenizer controls the input
representation but may interact differently with each formulation. Full-parameter fine-tuning was not evaluated
and could change the relative performance.

\newpage
\phantomsection\label{sec:refs}

\bibliographystyle{iclr2027_conference}
\bibliography{references}

\newpage
\appendix

\section*{Appendices}
\label{app:main}
\renewcommand{\thesubsection}{\Alph{subsection}}

\subsection{Pretraining Hyperparameters}
\label{app:hparams}

\paragraph{Stage-1: VQ Tokenizer Training.}
Table~\ref{tab:hparams-vq} lists the hyperparameters for training the
vector-quantized neural tokenizer. The tokenizer is trained once and
frozen before all Stage-2 runs.

\begin{table}[!htbp]
  \caption{Hyperparameters for Stage-1 VQ tokenizer training.}
  \label{tab:hparams-vq}
  \centering
  \small
  \begin{tabular}{l l}
    \toprule
    \textbf{Hyperparameters} & \textbf{Values} \\
    \midrule
    \multicolumn{2}{l}{\textit{Encoder}} \\
    \quad Transformer encoder layers & 10 \\
    \quad Attention heads             & 4 \\
    \quad Hidden size                 & 768 \\
    \quad MLP size                    & 3{,}072 \\
    \midrule
    \multicolumn{2}{l}{\textit{Decoder (raw \& frequency)}} \\
    \quad Transformer decoder layers & 4 \\
    \quad Attention heads             & 4 \\
    \quad Hidden size                 & 768 \\
    \midrule
    \multicolumn{2}{l}{\textit{Codebook}} \\
    \quad Codebook size               & $1{,}024 \times 128$ \\
    \quad EMA decay                   & 0.99 \\
    \quad Commitment weight $\beta$   & 1.0 \\
    \midrule
    \multicolumn{2}{l}{\textit{Training}} \\
    \quad Batch size                   & 400 \\
    \quad Peak learning rate           & $2\times10^{-5}$ \\
    \quad Minimal learning rate        & $1\times10^{-6}$ \\
    \quad Learning rate scheduler      & Cosine \\
    \quad Optimizer                    & AdamW \\
    \quad Adam $\beta$                 & $(0.9, 0.999)$ \\
    \quad Weight decay                 & $1\times10^{-4}$ \\
    \quad Total epochs                 & 60 \\
    \quad Warmup epochs                & 5 \\
    \bottomrule
  \end{tabular}
\end{table}

\paragraph{Stage-2: Self-Supervised Pretraining.}
All training runs used NVIDIA H100 GPUs on 4-GPU or 8-GPU nodes.
The Stage-2 models share the same optimizer schedule, data sampling,
preprocessing, tokenizer, and architecture, while the objective varies. Table~\ref{tab:scales} lists the shared
backbone configuration and Table~\ref{tab:hparams-shared} the training settings.

\begin{table}[!htbp]
  \caption{Shared Stage-2 backbone configuration. Parameter counts are reported for
  the trainable GPT-2 backbone alone and combined with the frozen Stage-1 VQ
  encoder.}
  \label{tab:scales}
  \centering
  \small
  \begin{tabular}{ccccc}
    \toprule
    $L$ (blocks) & $H$ (heads) & $D$ (hidden) & Backbone & + VQ encoder \\
    \midrule
    24 & 16 & 1{,}024 & 305.7\,M & 377.0\,M \\
    \bottomrule
  \end{tabular}
\end{table}

\begin{table}[!htbp]
  \caption{Hyperparameters for Stage-2 runs.}
  \label{tab:hparams-shared}
  \centering
  \small
  \begin{tabular}{l l}
    \toprule
    Parameter & Value \\
    \midrule
    Input channels                      & 4 \\
    Patch size                          & 128 samples (1 s)  \\
    Block size (tokens)                 & 240 \\
    Window length                       & 60 s \\
    Meditation windows / sess.          & 10 \\
    Sleep windows / sess.               & 300 \\
    Total epochs                        & 50 \\
    Warmup epochs                       & 3 \\
    LR schedule                         & cosine \\
    Peak learning rate                  & $6\times10^{-4}$ \\
    Minimum learning rate               & $6\times10^{-5}$ \\
    Optimizer                           & AdamW, $\beta_1{=}0.9$, $\beta_2{=}0.95$, weight decay $0.1$ \\
    Gradient clip                       & 1.0 \\
    Batch size                          & 1{,}024 \\
    \bottomrule
  \end{tabular}
\end{table}

\paragraph{SLCL augmentations and readout.}
Each window independently undergoes one augmentation at random, applied to the
raw EEG before the frozen tokenizer. These augmentations include temporal masking of 10--30\% of samples
within a patch, amplitude scaling by a factor in $[0.5,2]$, additive Gaussian
noise, or a time shift of 10--100 samples. Gaussian noise is applied as
$x'=x+0.3\epsilon$, where $\epsilon_i\sim\mathcal{N}(0,(r\sigma_x)^2)$
independently, $r\sim\mathcal{U}(0.2,0.8)$, and $\sigma_x$ is computed across
all elements of the input window, pooling channels and time.
The model outputs are mean-pooled and $\ell_2$-normalized. The temperature is $\tau=0.05$ and
the KoLeo weight is $10^{-5}$, as in Equation~\ref{eq:cl-loss}.

\FloatBarrier
\subsection{EEG Feature Definitions}
\label{app:features}
This appendix defines the EEG features used for feature erasure (Appendix~\ref{app:reliance}).

\paragraph{Shared spectral estimation.}
For each channel, we estimate the power spectral density using Welch's
method with four-second Hann windows, 50\% overlap, and mean removal
within each segment \citep{welch1967spectra}. The sampling rate is
128~Hz. We use six frequency bands: $\delta=[1,4)$,
$\theta=[4,8)$, $\alpha=[8,12)$, $\sigma=[12,16)$,
$\beta=[16,30)$, and $\gamma=[30,45]$~Hz.
Band power is calculated by trapezoidal integration over the
frequency bins within each band.

\paragraph{Relative band power.}
For each channel and band $b$, we calculate
$\log_{10}(P_b/\sum_k P_k)$, where $P_b$ is the band power
and the denominator sums power across all six bands.
Feature erasure uses the relative
power in the delta, theta, alpha, sigma, and beta bands, together with the
logarithm of total power over 1--45~Hz, at each of the four channels.

\paragraph{Spectral exponent and fitted log-power at 10~Hz.}
For each channel, we fit log-power against log-frequency over
2--40~Hz using Theil--Sen regression, whose slope is the median
of the slopes between pairs of observations
\citep{abbaspoor2026drift}. Writing the fitted spectrum as
$\log_{10}P(f)=a+s\log_{10}f$, we define the spectral exponent
as $-s$ and fitted log-power at 10~Hz as $a+s\log_{10}(10)$.
The intercept is calculated as
$a=\operatorname{median}(\log_{10}P)
-s\operatorname{median}(\log_{10}f)$.

\paragraph{Alpha-peak frequency and height.}
For each channel, we fit the power spectrum over 2--40~Hz
as an aperiodic background plus oscillatory peaks
\citep{donoghue2020spectra}. Among peaks with centre frequencies
within 7--13~Hz, we select the peak with the greatest height
above the fitted background. Its centre frequency defines
alpha-peak frequency, while its height above the background
in log-power units defines alpha-peak height. Height therefore
measures the prominence of the peak rather than total
alpha-band power.
We retain only spectra for which the fitted model explains at least
90\% of the variance in log power.

\paragraph{Inter-channel coherence.}
We calculate magnitude-squared coherence between channels $x$ and $y$ as
$|S_{xy}(f)|^2/[S_{xx}(f)S_{yy}(f)]$, where $S_{xy}$ is the
cross-spectrum and $S_{xx}$ and $S_{yy}$ are the power spectra
\citep{halliday1995framework}. Estimation uses the native reference
and the same Welch settings described above.
We average coherence over frequency bins separately within
delta [1,4)~Hz and alpha [8,12)~Hz.
Each band provides three values: AF7--AF8 coherence,
TP9--TP10 coherence, and mean coherence across the four
frontal--temporal channel pairs.
This sensor-space measure describes spectral association
between channels rather than establishing neural communication
\citep{miljevic2022connectivity}.

\paragraph{Alpha asymmetry.}
Using the alpha-band power defined above, we calculate asymmetry
as right-minus-left natural-log power
\citep{smith2017asymmetry,hashemi2016population}, using
AF8 and AF7 for frontal asymmetry and TP10 and TP9 for
temporoparietal asymmetry. Positive values indicate greater
right-channel alpha power, while negative values indicate
greater left-channel alpha power. Each asymmetry measure
provides one scalar value per window.

\paragraph{Relative delta-, alpha-, and beta-power trends.}
These features measure whether relative band power increases
or decreases across a window, motivated by observations of
temporal variation in EEG power \citep{benwell2019drift}.
For each one-second channel patch, we remove its mean and
sum squared FFT magnitudes within each of the six bands,
using a rectangular window. We divide each band's power
by the sum across all six bands, apply a logarithmic transform,
and average across channels at each second.
For delta, alpha, and beta separately, Kendall's tie-corrected
$\tau$ between time and the resulting 60-point series defines
the trend \citep{abbaspoor2026drift}.
Positive values indicate an increasing tendency and negative
values a decreasing tendency. Each band produces one scalar
value per window.
\FloatBarrier
\subsection{Feature Erasure}
\label{app:reliance}
\paragraph{Joint erasure.}
For each task, layer, and subset $S$ of the available feature families
(Appendix~\ref{app:features}), we fit a single affine LEACE map
\citep{belrose2023leace} on the training participants. The map removes the
linear association between the representation and the features in $S$ with
minimal distortion. The task readout is fitted once on the intact
representation and is not retrained after erasure. For ISV, which uses nearest-neighbour retrieval instead of a
trained probe, the eraser is fitted on separate participants and applied to both query and gallery embeddings. Let $P$ denote the intact
score and $E(S)$ the score after erasing $S$, and define $w(S)=P-E(S)$. The
Shapley allocation \citep{shapley1953value} of family $f$ among the $m$
available families $\mathcal F$ is
\begin{equation}
\phi_f=\sum_{S\subseteq\mathcal F\setminus\{f\}}
\frac{|S|!\,(m-|S|-1)!}{m!}
\bigl[w(S\cup\{f\})-w(S)\bigr],
\end{equation}
so that the allocations sum to the joint loss $P-E(\mathcal F)$.
Figure~\ref{fig:reliance-atlas} stacks the positive allocations.

\paragraph{Untrained reference.}
The same procedure is applied to the untrained backbone with the matching
attention mask, with separately fitted readouts and erasers. With $P_u$ and
$E_u(\mathcal F)$ denoting its intact and erased scores, the pink region in
Figure~\ref{fig:reliance-atlas} is $E(\mathcal F)-E_u(\mathcal F)$, the
difference between trained and untrained scores after erasure.
\FloatBarrier

\subsection{Downstream Datasets}
\label{app:datasets}

\paragraph{Consumer-EEG downstream.}
The consumer-EEG datasets use the preprocessing in Section~\ref{sec:setup}.
Their participants were selected from users excluded from pretraining.

\begin{itemize}[leftmargin=*]

\item \textbf{Gender.}
  This is a binary classification task distinguishing Male from Female
  participants. Each user contributes one meditation session. The dataset
  contains 4{,}188 sessions in total (2{,}110 Male / 2{,}078 Female).

\item \textbf{Age Regression.}
  This is a regression task predicting participant age in the
  range of 18 to 80 years. The dataset contains 4{,}149 sessions with a
  mean age of 48.2 years and a median of 47.0 years.

\item \textbf{Sleep.}
  This is a 5-class classification task over the stages Wake, N1, N2, N3,
  and REM. Labels were assigned by one expert using 30-second epochs
  following AASM guidelines. The dataset contains 355 sessions.

\item \textbf{Hori.}
  This is a 9-class classification task over the Hori wake-to-sleep
  transition stages H0 through H8 \citep{strauss2022drowsiness}. Labels were assigned by one expert scorer
  using 10-second epochs. The dataset contains 85 sessions.

\item \textbf{Inter-Subject Variability.}
  This is a 662-class nearest neighbour evaluation task. The dataset was constructed by
  selecting 662 subjects from the meditation corpus, each contributing exactly
  5 meditation sessions (3{,}310 sessions total). It is evaluated via
  cosine-similarity 1-NN over $\ell_2$-normalized pooled embeddings.

\item \textbf{Sleep-Onset Trajectory Prediction (SOTP).}
  \label{app:sotp}
  This is a forecasting task on the public NEMAR nm000287 Muse sleep-onset dataset (540 sessions from 203 participants), using channels TP9, AF7, AF8, and TP10. Inputs are scored at five-second intervals up to N2 onset. Each input is the 60 seconds of EEG ending at time $t$, filtered causally from the recording start. For band $b\in\{\theta,\alpha\}$, let $L_b(e)$ denote the four-channel mean log$_{10}$ Welch band power over the 30 seconds ending at $e$. The target is $L_b(t+h)-L_b(t)$ for $h\in\{1,2,5\}$ minutes. Each future target window starts after the input ends. We fit ridge regression on frozen, mean-pooled embeddings with nested regularization selection in five participant-grouped folds. All models use the same windows and folds. We report mean $R^2$ over the six correlated targets, treating them as one task.

\end{itemize}

\label{app:consumer-protocol}
Mean-pooling produces one embedding per window, with 1{,}024 dimensions
for each pretrained backbone and 768 dimensions for VQ-only.
Participants are divided into five disjoint folds shared across models.
In each iteration, one fold is held out for testing, while participants
in the remaining four folds are split 80/20 into training and validation
subsets for regularization selection.
Logistic regression uses at most 5{,}000 iterations and
$C\in\{10^{-4},10^{-3},10^{-2},10^{-1},1,10,100\}$.
Ridge regression uses
$\alpha\in\{10^{-2},10^{-1},1,10,10^2,10^3,10^4\}$.
Regularization is selected using validation Cohen's $\kappa$ for sleep
and Hori, balanced accuracy for gender, and mean absolute error for age.
The probe is then refitted on all four non-test folds using the selected
regularization before evaluation on the held-out test fold.

For ISV, each of the 662 participants contributes five sessions.
In each of five evaluation folds, one session per participant provides
query windows, while the other four provide gallery windows.
Each query window is assigned the participant label of its nearest
gallery window using cosine similarity between $\ell_2$-normalized
embeddings, without combining predictions across windows.
Every session serves once as the query session, and we report mean
top-1 accuracy and population standard deviation across the five folds.

\paragraph{TUAB and TUEV.}
\label{app:public-protocol}
TUAB is a binary normal/abnormal EEG classification task, while TUEV
classifies events as spike and sharp wave, generalized periodic epileptiform
discharge, periodic lateralized epileptiform discharge, eye movement,
artifact, or background. Both retain the dataset-provided test partition.
The remaining participants are split into training and validation sets at
80/20 for TUAB and 90/10 for TUEV, with the same splits used across models
and probe seeds.

Both datasets are converted to an approximate four-channel Muse montage
from six source electrodes (FP1, FP2, F7, F8, T5, T6). With the synthetic
frontal reference $r=(FP1+FP2)/2$, the model inputs are
\[
\begin{aligned}
x_{\mathrm{TP9}} &= T5-r, &
x_{\mathrm{AF7}} &= (FP1+F7)/2-r, \\
x_{\mathrm{AF8}} &= (FP2+F8)/2-r, &
x_{\mathrm{TP10}} &= T6-r.
\end{aligned}
\]
Each constructed channel is assigned the positional embedding of its
corresponding Muse channel (TP9, AF7, AF8, or TP10). The source electrodes
approximate these locations but do not match them exactly.
Recordings undergo 0.1--49~Hz bandpass filtering, line-noise notch filtering,
and resampling to 128~Hz before window extraction. TUAB uses non-overlapping
10~s windows from the start of each recording, discarding incomplete tails
and assigning the recording label to each window. For TUEV, we extract one 5~s window centred on the midpoint of each annotated event.

We train a single fully connected layer preceded by dropout on frozen,
mean-pooled embeddings using cross-entropy loss and AdamW.
Validation balanced accuracy guides learning-rate scheduling, early
stopping, and checkpoint selection. We evaluate the selected checkpoint
on individual TUAB windows or TUEV events and report mean balanced
accuracy and population standard deviation across ten random seeds
using the same data split.

\paragraph{Bandpower baseline.}
\label{app:bandpower}
The bandpower baseline in Table~\ref{tab:linear-probing} uses handcrafted spectral features in place of model
embeddings. For each of the four channels, the power spectral density is estimated with Welch's method, using
four-second Hann segments, 50\% overlap, and constant detrending. From it we compute 12 features: the log power
and the relative power in the $\delta$ [0.5,\,4), $\theta$ [4,\,8), $\alpha$ [8,\,13), $\beta$ [13,\,30), and
$\gamma$ [30,\,45)~Hz bands, the spectral slope from a least-squares fit of log power against log frequency, and
the log total power over 0.5--45~Hz. Band powers are computed by trapezoidal integration, and relative powers are
normalized by the total power. This gives 48 features per window.

\subsection{LoRA Fine-Tuning Protocol}
\label{app:finetune}

We fine-tune the three pretrained models using rank-8 LoRA adapters
in the attention projections of every backbone block, while keeping
the Stage-1 tokenizer frozen. Learning rate, adapter dropout, and
training duration are selected on validation data for each model
and task.

For the consumer-EEG tasks of sleep, Hori, age, gender, and SOTP, we use
five participant-disjoint folds, holding out one fold for testing
in each iteration. For TUAB and TUEV, we repeat fine-tuning five
times with different random seeds, using the same training,
validation, and official test partitions in every run.
For each pretraining seed, the score is the mean across the five folds or five runs.
Table~\ref{tab:linear-probing} reports the mean and population standard deviation of these scores over the three
pretraining seeds, next to the frozen-probe results.

\subsection{Compute-Matched Pretraining}
\label{app:rev-compute}
The main comparison trains every objective on the same corpus for the same
number of epochs. The compute per epoch nevertheless differs because of how
each objective is defined. MAE makes two backbone passes per window with
complementary masks, whereas AR computes all next-token predictions in a single
causal pass and SLCL processes each window once. MAE therefore uses the most
backbone compute. To test whether this difference explains the results, we
retrain AR and SLCL for longer, until all three objectives use the same
backbone compute as MAE, approximately $1.01\times10^{20}$ FLOPs and matched
within 0.5\% (Table~\ref{tab:rev-compute}).

\begin{table}[!ht]
  \caption{Frozen probing at matched backbone compute (mean $\pm$ standard deviation over five evaluation folds, or ten probe seeds for TUAB and TUEV). Lower is better for age, and higher is better for all other metrics.}
  \label{tab:rev-compute}
  \centering\small\setlength{\tabcolsep}{4pt}
  \begin{tabular}{lrrr}
\toprule
Task & AR & MAE & SLCL \\
\midrule
Sleep & $0.657 \pm 0.017$ & $0.692 \pm 0.008$ & $0.636 \pm 0.015$ \\
Hori & $0.310 \pm 0.025$ & $0.312 \pm 0.016$ & $0.284 \pm 0.022$ \\
Age $\downarrow$ & $8.15 \pm 0.22$ & $7.61 \pm 0.13$ & $8.35 \pm 0.16$ \\
Gender & $0.674 \pm 0.013$ & $0.722 \pm 0.008$ & $0.679 \pm 0.011$ \\
ISV & $0.180 \pm 0.005$ & $0.305 \pm 0.010$ & $0.538 \pm 0.003$ \\
TUAB & $0.764 \pm 0.003$ & $0.780 \pm 0.002$ & $0.771 \pm 0.006$ \\
TUEV & $0.479 \pm 0.016$ & $0.537 \pm 0.009$ & $0.402 \pm 0.025$ \\
SOTP $R^2$ & $0.468 \pm 0.024$ & $0.459 \pm 0.023$ & $0.314 \pm 0.020$ \\
\bottomrule
\end{tabular}
\end{table}

MAE has the highest score on six of the seven tasks other than SOTP, SLCL retains its
ISV lead, and AR has the highest SOTP score. The leading objectives therefore match those of the same pretraining
runs trained for an equal number of epochs.
\FloatBarrier

\subsection{Cross-Night Subject Specificity within Sleep Stages}
\label{app:rev-cross-night}
We test whether representations distinguish participants across nights while
the sleep stage is held fixed, using the sleep cohort. For each stage, every
eligible participant (at least two nights with ten windows of that stage)
contributes ten randomly sampled windows from each of two nights, identical
across models. Each final-layer embedding is assigned to its nearest neighbour
by cosine similarity among the windows of other nights, and a hit occurs when
the retrieved window belongs to the same participant.

SLCL achieves the highest hit rate in every stage, approximately 1.5 to 2 times
that of MAE and AR (Table~\ref{tab:rev-cross-night}). These results use one
pretraining seed and cohorts of 32--43 participants per stage.

\enlargethispage{2\baselineskip}\begin{table}[H]
  \caption{Retrieval of the same participant across nights within each sleep stage, using final-layer embeddings. Scores are participant-averaged top-1 hit rates, and bold marks the highest score per stage.}
  \label{tab:rev-cross-night}
  \centering\small
  \begin{tabular}{lrrrrr}
    \toprule
    Stage & Participants & Random chance & AR & MAE & SLCL \\
    \midrule
    W  & 41 & 0.0123 & 0.079 & 0.095 & \textbf{0.159} \\
    N1 & 32 & 0.0159 & 0.114 & 0.130 & \textbf{0.197} \\
    N2 & 43 & 0.0118 & 0.094 & 0.088 & \textbf{0.173} \\
    N3 & 35 & 0.0145 & 0.179 & 0.134 & \textbf{0.291} \\
    \bottomrule
  \end{tabular}
\end{table}
\FloatBarrier

\end{document}